\documentclass{article}
\usepackage{iclr2027_conference,times}
\iclrfinalcopy
\usepackage[T1]{fontenc}
\usepackage[utf8]{inputenc}
\usepackage{amsmath,amssymb,amsthm,mathtools}
\usepackage{graphicx,booktabs,multirow,tabularx,array,adjustbox}
\usepackage{xcolor,microtype,xspace}
\usepackage{hyperref,url}
\usepackage{float,placeins}
\hypersetup{colorlinks=true,linkcolor=black,citecolor=black,urlcolor=black,
 pdftitle={Solving One Problem with Another: Linear-Cost Diffusion for Long-Context Language Modeling},pdfauthor={Jiaquan Zhang; Yunbo Long; Pengze Li; Zihang Zeng; Xi Chen},pdfsubject={LaLanD: Linear Attention Language Diffusion}}
\newcommand{\method}{LaLanD\xspace}
\newcommand{\R}{\mathbb R}
\newcommand{\E}{\mathbb E}
\newcommand{\KL}{\operatorname{KL}}
\newcommand{\mask}{\mathtt{[MASK]}}
\title{Solving One Problem with Another:\\Linear-Cost Diffusion for Long-Context\\Language Modeling}
\author{%
\textbf{Jiaquan Zhang}$^{1,3,}$\thanks{Equal contribution.}\hspace{0.4em}$^{,}$%
\thanks{Corresponding authors.}\quad
\textbf{Yunbo Long}$^{2,}$\footnotemark[1]\hspace{0.4em}$^{,}$%
\footnotemark[2]\quad
\textbf{Pengze Li}$^{1}$\quad
\textbf{Zihang Zeng}$^{1,3}$\quad
\textbf{Xi Chen}$^{1,}$\footnotemark[2]\hspace{0.4em}\\[0.5ex]
\normalfont $^{1}$Artificial Intelligence Innovation and Incubation Institute, Fudan University\\
\normalfont $^{2}$Department of Engineering, University of Cambridge\\
\normalfont $^{3}$Shanghai Innovation Institute
}
\begin{document}
\hypersetup{hypertexnames=false}
\raggedbottom
\maketitle
\lhead{Preprint}
\begin{abstract}
Long-context generation must integrate distant evidence while controlling
the cost of repeated token prediction. We present \method{} (Linear
Attention Language Diffusion), which combines absorbing-mask diffusion
with bidirectional RWKV-7 recurrence. Each round predicts unresolved
tokens from the observed context and previously revealed answer tokens.
Independently parameterized forward and reverse RWKV-7 streams are
combined by a token- and feature-dependent gate. Noise-level modulation
conditions the fused representation on the denoising stage. This design
integrates visible evidence from both directions within each pass,
while the evolving answer canvas supplies updated conditioning across
rounds.
LaLanD at the 1.3B configuration scale, trained from scratch on
120B DCLM tokens, achieves
lower masked-diffusion perplexity estimates on five of seven test
corpora than published full-attention MDLM and DiffuMamba results
at the same DCLM token budget.
Its six-task zero-shot mean is the highest in the evaluated panel at
40.11\%, compared with 39.55\% for the 2.74B DiffuMamba
configuration. LaLanD also leads this configuration on 14 of 16
LongBench-derived tasks, including all seven reading tasks, with a
macro mean of 6.65 versus 5.07. It preserves a 64K-to-1K
relative perplexity of 0.901 versus 21.720. With fixed-size recurrent
states, its $K$ full-canvas denoising rounds require
$O(K(H+N))$ sequence-mixing operations.

\end{abstract}
\section{Introduction}
\label{sec:intro}
Long-context language modeling requires a model to combine evidence
across distant positions. In document reading, summarization, and code
completion, the information needed for a prediction can be distributed
throughout the input \citep{bai2024longbench}. Masked diffusion adds a
further requirement: as tokens are revealed, the model must use the
changing context to predict the positions that remain unresolved. This
makes both the propagation of contextual information and its integration
at each masked position central to the denoiser's design.

Recurrent sequence models and masked diffusion address complementary
aspects of this problem. Linear-attention and recurrent architectures
propagate information through compact states with linear sequence-mixing
cost \citep{katharopoulos2020linear,yang2024gla,peng2025rwkv7}. Their
standard autoregressive decoders generate tokens in a fixed left-to-right
order. Masked diffusion instead predicts unresolved positions in parallel,
using visible tokens on either side, and progressively reveals an answer
canvas \citep{austin2021d3pm,sahoo2024mdlm,nie2025llada}. Dense attention
provides this bidirectional access at quadratic mixing cost per full-canvas
pass. Combining recurrence with diffusion therefore raises an architectural
question: how should recurrent memory preserve and transform distant
evidence while supporting bidirectional prediction at every denoising round?

Recent recurrent diffusion models offer different answers. DiffuMamba
uses bidirectional Mamba-2 streams with additive fusion
\citep{singh2025diffumamba}, while \mbox{B$^3$D-RWKV} adapts pretrained
causal RWKV through a triplet-block layout for blockwise denoising
\citep{lin2026triplet}. Our design focuses on two connected choices:
\emph{how existing memory is updated within each pass}, and
\emph{how the two directional representations are combined}.
The first determines how information is retained and transformed as new
context arrives. The second determines how each unresolved position uses
preceding and succeeding evidence as the answer is progressively revealed.

\begin{figure}[t]
\centering
\includegraphics[width=\linewidth]{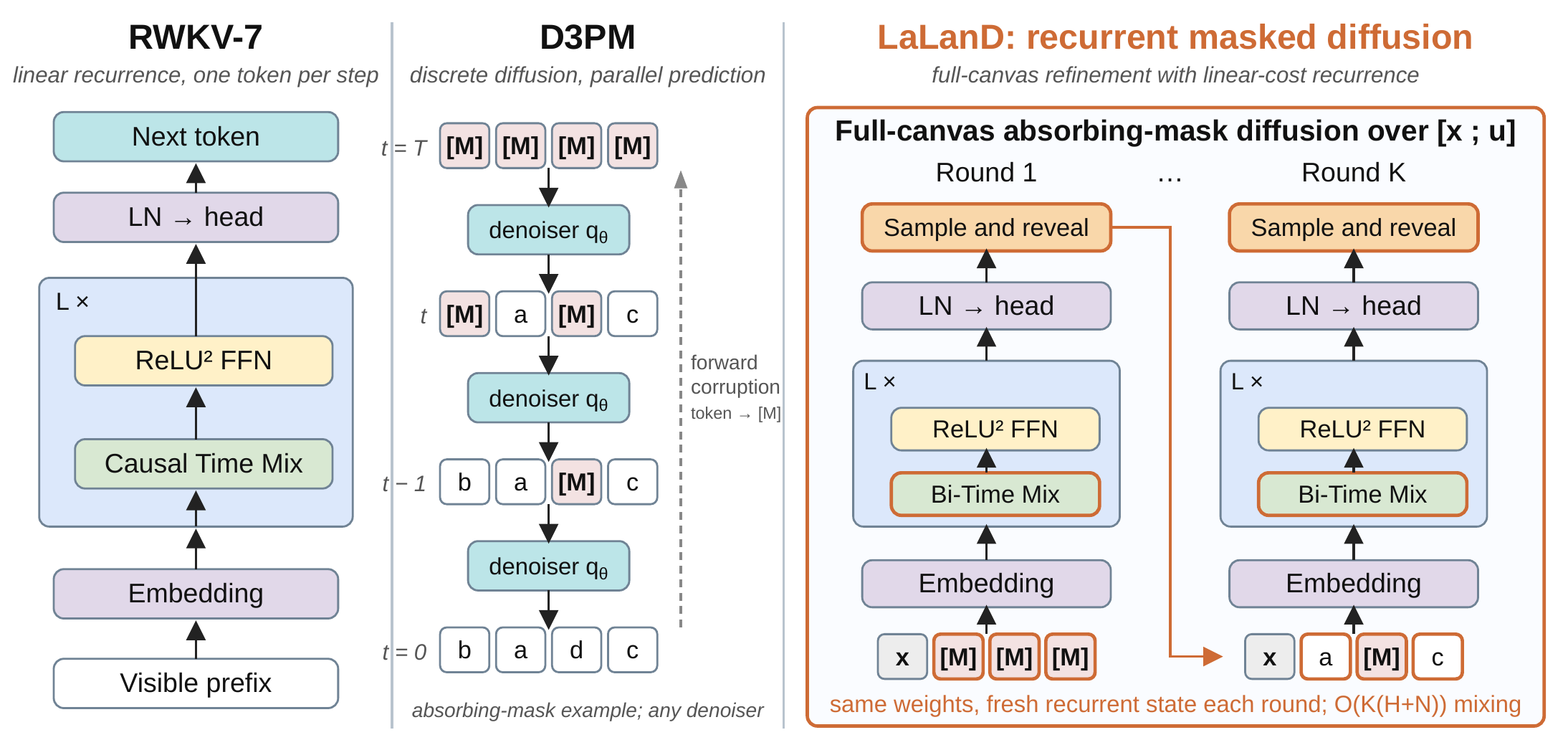}
\caption{\textbf{From causal recurrence to LaLanD.}
Left: RWKV-7 predicts tokens causally. Middle: absorbing-state discrete diffusion~\citep{austin2021d3pm}
corrupts tokens and learns a reverse
clean-token denoiser. Right: LaLanD uses bidirectional RWKV-7 over
$[\mathbf x;\mathbf u]$ to predict masked positions in parallel and
sample and reveal tokens for the next round. Here $\mathbf x$ is the
observed context, $\mathbf u$ the answer canvas, $K$ the number of
rounds, and [M] denotes $\mask$. Orange highlights the architectural
changes.}
\label{fig:refinement}
\end{figure}

We introduce \method{}, \emph{Linear Attention Language Diffusion}
(Figure~\ref{fig:refinement}), a full-canvas masked diffusion model built
on bidirectional RWKV-7. At the memory level, LaLanD uses RWKV-7's
generalized delta-rule recurrence, which combines channel-dependent decay
with an input-dependent rank-one correction to the existing matrix-valued
state \citep{peng2025rwkv7}. This permits selective transformations of
stored information along feature directions. In Mamba-2's SSD recurrence,
existing memory instead propagates through an input-dependent scalar
retention coefficient within each head \citep{dao2024mamba2}. These state
transitions provide distinct ways to process context at linear mixing cost.

LaLanD learns separate forward and reverse RWKV-7 streams and combines
their aligned outputs through a gate for each token and feature dimension.
The gate makes the relative contribution of the two directions depend on
the current representation. Noise-level modulation conditions the fused
representation on the denoising stage. Each round processes the context and
partially revealed answer, then samples and reveals tokens to provide
evidence for the next round. The recurrent states are recomputed in each
pass; the visible token canvas carries information between rounds.
For context length $H$, answer length $N$, and $K$ rounds, sequence mixing
costs $O(K(H+N))$ at fixed model dimensions. Recurrent state size is
independent of sequence length, while the canvas and token representations
scale with the processed length.

We evaluate the design through from-scratch DCLM pretraining at nominal
scales of 0.24B and 1.3B, using 25B and 120B tokens, respectively
\citep{li2024dclm}. The published MDLM and DiffuMamba references use
aligned corpora, tokenization, training context lengths, and token budgets.
At 1.3B, LaLanD achieves lower masked-diffusion perplexity estimates than
both references on five of seven corpora, including 48.17 versus 99.04
for DiffuMamba on PTB (Table~\ref{tab:rb-language}). The component study
compares bidirectional recurrence and noise modulation
(Table~\ref{tab:rb-components}); fusion sensitivity is reported in
Appendix~\ref{sec:fusion-sensitivity}. The six-task
zero-shot QA mean is the highest in the evaluated panel at 40.11\%,
compared with 39.55\% for the 2.74B DiffuMamba configuration
(Table~\ref{tab:rb-full-qa}).

The long-context evaluations examine document understanding and length
extrapolation separately. Across the full 16-task LongBench-derived panel,
LaLanD exceeds the 2.74B DiffuMamba configuration on 14 tasks,
including all seven reading tasks, and achieves a macro mean of 6.65
versus 5.07 (Table~\ref{tab:rb-longbench-panel}). In packed-text evaluation,
LaLanD trained with 1K-token windows attains a mean 64K-to-1K perplexity
ratio of 0.901, compared with 21.720 for the 2.74B DiffuMamba
configuration (Table~\ref{tab:rb-scaling}).
Contributions are shown below:
\begin{itemize}
\item \textbf{Bidirectional recurrent memory for masked diffusion.}
We develop a full-canvas denoiser with independently learned forward and
reverse RWKV-7 streams, using generalized delta-rule memory updates to
propagate contextual evidence at linear sequence-mixing cost.
\item \textbf{Content-adaptive directional fusion.}
We introduce token- and feature-dependent gating between aligned
directional representations and integrate it with diffusion noise
modulation, allowing the denoiser to adjust how it combines evidence
from both sides of each unresolved position.
\item \textbf{Improved text modeling and long-context performance.}
LaLanD at the 1.3B configuration scale improves perplexity estimates over
both published references on five of seven corpora and exceeds the
2.74B DiffuMamba configuration on 14 of 16 document tasks,
with stable packed-text modeling from 1K to 64K.
\end{itemize}

\section{Related Work}
\label{sec:related}
\paragraph{Discrete diffusion language models.}
D3PM formulates diffusion over categorical states using structured
transition matrices, including an absorbing mask state
\citep{austin2021d3pm}. SEDD learns ratios of discrete data probabilities
through score-entropy training~\citep{lou2024sedd}. MDLM develops masked
diffusion with a simplified denoising objective and a clean-token
parameterization~\citep{sahoo2024mdlm}; LLaDA scales masked-token
prediction to large language models~\citep{nie2025llada}.
MDLM and LLaDA use dense-attention denoisers.

\paragraph{Linear attention and state-space language models.}
Linear Transformers replace pairwise softmax attention with feature-map
products whose sufficient statistics admit recurrent accumulation
\citep{katharopoulos2020linear}. Gated linear attention makes memory
retention input-dependent~\citep{yang2024gla}; RWKV develops recurrent
token mixing, with RWKV-7 using generalized delta-rule state updates
\citep{peng2023rwkv,peng2025rwkv7}. In the state-space family, S4
models long-range sequences through structured dynamical systems
\citep{gu2022s4}. Mamba introduces input-dependent selective state
updates, and Mamba-2 connects structured state-space computation with
attention through state-space duality~\citep{gu2024mamba,dao2024mamba2}.

\paragraph{Combining linear sequence models with diffusion.}
DiffuMamba uses bidirectional Mamba denoisers for masked language
modeling~\citep{singh2025diffumamba}. Triplet-Block Diffusion RWKV
combines RWKV recurrence with parallel bidirectional discrete diffusion
\citep{lin2026triplet}. Linear-attention retrofits instead preserve
softmax attention within an active denoising block while linearizing
attention over preceding blocks~\citep{kim2026retrofit}.

\paragraph{Decoding schedules and error analysis.}
Beyond the choice of backbone, the reveal schedule determines which
predictions become evidence for later rounds. Progressive Refinement
Regulation learns a
token-wise temperature controller from evolving denoising trajectories
\citep{wan2026prr}. Factorization-error analysis separates dependence
lost through parallel sampling from errors in learned conditionals
\citep{lavenant2025factorization}.
\FloatBarrier
\section{Method}
\label{sec:method}
LaLanD combines absorbing-mask diffusion with a bidirectional RWKV-7
denoiser. Each round predicts unresolved tokens from the observed
context and the partially revealed answer. We describe the conditional
prediction objective, the recurrent architecture, and the training and
generation procedures below.

\subsection{Conditional token diffusion}
\label{sec:canvas}
\begin{figure}[t]
\centering
\includegraphics[width=\linewidth]{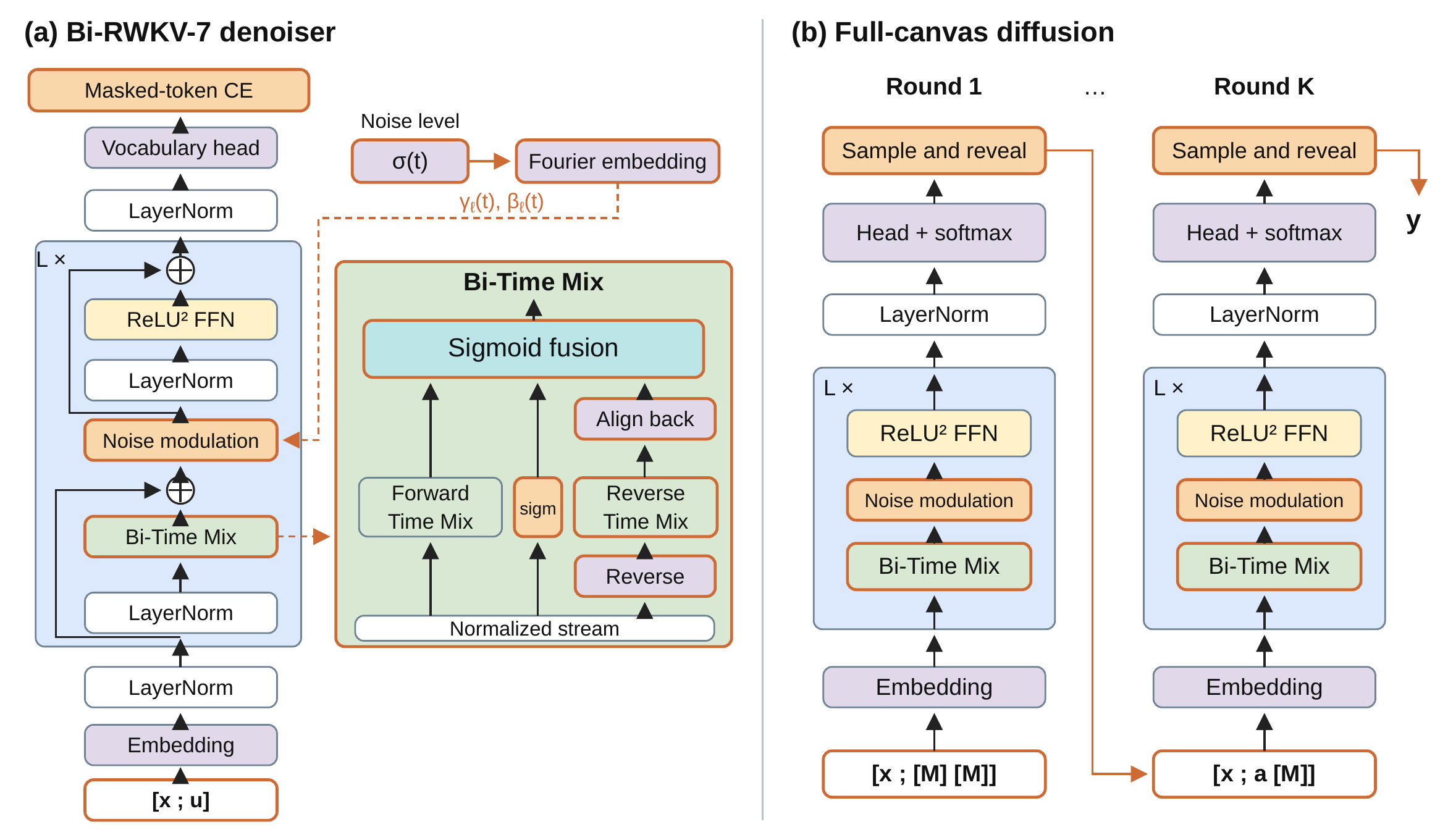}
\caption{\textbf{LaLanD denoiser and full-canvas diffusion.}
(a) Learned sigmoid fusion combines forward and reverse RWKV-7
Time Mix streams after realigning the reverse output. Noise-level features from
$\sigma(t)$ modulate the fused residual stream before the shared FFN.
The clean-token head supplies the masked-token training objective.
(b) Each round revisits the full canvas, samples and reveals tokens,
and supplies them as conditioning for subsequent rounds. Dashed
arrows show the expanded mixer view and the noise-conditioning path.
FFN and CE denote feed-forward network and cross-entropy; [M]
denotes $\mask$.}
\label{fig:architecture}
\end{figure}

We use bold symbols for token sequences, vectors, and matrices.
Let $H$ and $N$ be the context and answer lengths, and let
$\mathcal V$ be the clean output vocabulary. Write
$\mathbf{x}=(x_1,\ldots,x_H)$ for the observed context and
$\mathbf{y}=(y_1,\ldots,y_N)\in\mathcal V^N$ for the target answer.
An answer canvas $\mathbf{u}\in(\mathcal V\cup\{\mask\})^N$
contains a visible token or a mask at each position. For a cutoff
$0<\epsilon<1$, define the masking probability
$\rho(t)=(1-\epsilon)t$ and noise coordinate
$\sigma(t)=-\log(1-\rho(t))$, with $t\in[0,1]$.
Given mask indicators $\mathbf m\in\{0,1\}^N$, the corrupted
canvas and clean-token predictions are
\begin{equation}
 u_i=\begin{cases}\mask,&m_i=1,\\y_i,&m_i=0,\end{cases}
 \qquad
 q_\theta^i(v\mid\mathbf{x},\mathbf{u},t)
 =\operatorname{softmax}\!\left(
 f_\theta([\mathbf{x};\mathbf{u}],\sigma(t))_{H+i}
 \right)_v.
 \label{eq:token-diffusion}
\end{equation}
Here $f_\theta$ produces vocabulary logits at each of the $S=H+N$
positions, the semicolon denotes sequence concatenation, and the
softmax is normalized over $v\in\mathcal V$, excluding mask and
unused padding IDs. Independent indicators
$m_i\sim\operatorname{Bernoulli}(\rho(t))$ give the absorbing
corruption
$q_t(u_i\mid y_i)=(1-\rho(t))\mathbf1[u_i=y_i]
+\rho(t)\mathbf1[u_i=\mask]$
\citep{austin2021d3pm,sahoo2024mdlm}.
During conditional generation the context remains observed, while
the answer canvas is initialized with masks.

For a fixed corrupted canvas $\mathbf z=[\mathbf x;\mathbf u]$,
noise level $t$, and masked position $i$, let $Y_i$ be the random
clean token and $P_i(\cdot\mid\mathbf z)$ its true conditional
distribution. Suppressing the fixed time argument, the population
cross-entropy satisfies
\begin{equation}
 \E[-\log q_\theta^i(Y_i\mid\mathbf z)\mid\mathbf z]
 =\mathsf H(P_i(\cdot\mid\mathbf z))
 +\KL\!\left(P_i(\cdot\mid\mathbf z)
 \Vert q_\theta^i(\cdot\mid\mathbf z)\right),
 \label{eq:conditional-objective}
\end{equation}
where $\mathsf H$ denotes entropy and $\KL$ denotes
Kullback--Leibler divergence. This objective targets the clean-token
conditional distribution and permits different sequence mixers.

A Transformer denoiser computes dense attention
$\operatorname{softmax}(\mathbf Q\mathbf K^\top/\sqrt{d_k})\mathbf V$,
where $\mathbf Q,\mathbf K\in\R^{S\times d_k}$ contain query and
key vectors and $\mathbf V\in\R^{S\times d_v}$ contains values
\citep{sahoo2024mdlm,nie2025llada}. For a feature map
$\phi:\R^{d_k}\to\R^r$ with nonnegative inner products,
replacing the exponential kernel by
$\phi(\mathbf q_i)^\top\phi(\mathbf k_j)$ yields, whenever the
row sum is positive,
\begin{equation}
 \mathbf o_i^\top=
 \frac{\phi(\mathbf q_i)^\top\mathbf C}
      {\phi(\mathbf q_i)^\top\mathbf c},
 \qquad
 \mathbf C=\sum_j\phi(\mathbf k_j)\mathbf v_j^\top,
 \quad
 \mathbf c=\sum_j\phi(\mathbf k_j).
 \label{eq:linear-mixing}
\end{equation}
Here $\mathbf q_i$, $\mathbf k_j$, and $\mathbf v_j$ are column
vectors, and $\mathbf o_i\in\R^{d_v}$ is the output at position $i$.
The accumulator $\mathbf C\in\R^{r\times d_v}$ aggregates key--value
features and $\mathbf c\in\R^r$ normalizes the weights.
Associativity removes the pairwise attention matrix
\citep{katharopoulos2020linear}. In a causal scan these quantities
are prefix accumulators; a reverse scan provides access to the
opposite direction. Equation~\eqref{eq:linear-mixing} is exact for
the chosen feature kernel. LaLanD uses RWKV-7's learned, gated
state recurrence to implement its linear-cost sequence mixer.

\subsection{Bidirectional recurrent denoising}
\label{sec:denoiser}
The network embeds $[\mathbf x;\mathbf u]$, applies $L$
bidirectional RWKV-7 blocks of width $d$, and projects the final
normalized features to vocabulary logits. Let
$\mathbf H_\ell\in\R^{d\times S}$ contain the input features of
block $\ell$, with positions as columns, and define
$\mathbf Z_\ell=\operatorname{LN}_\ell(\mathbf H_\ell)$.
The operator $\mathcal R$ reverses the sequence columns. Forward
and reverse Time Mix modules compute
\begin{equation}
 \mathbf O_\ell^\rightarrow=F_\ell^\rightarrow(\mathbf Z_\ell),
 \qquad
 \mathbf O_\ell^\leftarrow=
 \mathcal R F_\ell^\leftarrow(\mathcal R\mathbf Z_\ell).
 \label{eq:directions}
\end{equation}
Each direction has its own RWKV-7 parameters and recurrent
computation \citep{peng2025rwkv7}. The reverse output is realigned
to the original token order before fusion. A learned sigmoid gate
combines both directional representations:
\begin{align}
 \mathbf G_\ell
 &=\operatorname{sigm}(\mathbf W_\ell^g\mathbf Z_\ell
                     +\mathbf b_\ell^g),\notag\\
 \overline{\mathbf H}_\ell
 &=\mathbf H_\ell+\mathbf G_\ell\odot\mathbf O_\ell^\rightarrow
 +(\mathbf1-\mathbf G_\ell)\odot\mathbf O_\ell^\leftarrow.
 \label{eq:fusion}
\end{align}
The outputs and gate have shape $d\times S$;
$\mathbf W_\ell^g\in\R^{d\times d}$ and
$\mathbf b_\ell^g\in\R^d$ are learned parameters, with the bias
broadcast across positions. The sigmoid acts elementwise,
$\odot$ denotes elementwise multiplication, and $\mathbf1$ is an
all-ones array. The gate adjusts the directional contributions for
each token and feature dimension. Layer normalization is shared
between the two directional branches.

A Fourier embedding of $\sigma(t)$ produces layer-specific scale
and shift vectors $\boldsymbol\gamma_\ell(t),
\boldsymbol\beta_\ell(t)\in\R^d$. These modulate the fused
residual stream before the shared feed-forward network:
\begin{equation}
 \widehat{\mathbf H}_\ell=
 (\mathbf1+\alpha\tanh\boldsymbol\gamma_\ell(t))
 \odot\overline{\mathbf H}_\ell
 +\alpha\tanh\boldsymbol\beta_\ell(t).
 \label{eq:time-modulation}
\end{equation}
Here $\alpha\geq0$ controls the modulation amplitude; the
nonlinearity acts elementwise, and the vectors are broadcast across
positions. The block output is
\begin{equation}
 \mathbf H_{\ell+1}=\widehat{\mathbf H}_\ell
 +\operatorname{FFN}_\ell\!\left(
 \operatorname{LN}'_\ell(\widehat{\mathbf H}_\ell)\right).
 \label{eq:ffn}
\end{equation}
The FFN operates once on the modulated fused stream.
Figure~\ref{fig:architecture}(a) shows both directional branches,
their fusion, and the noise-conditioning path.

\subsection{Training the token predictor}
\label{sec:training}
We train the clean-token predictor from scratch with absorbing-state
masking \citep{austin2021d3pm,sahoo2024mdlm}. For a packed training
sequence $\mathbf s=(s_1,\ldots,s_S)$, sample
$t\sim\operatorname{Unif}(\epsilon,1)$ and independent indicators
$m_i\sim\operatorname{Bernoulli}(\rho(t))$. Replacing the selected
tokens by $\mask$ gives $\widetilde{\mathbf s}$.
Let $p_\theta(s_i\mid\widetilde{\mathbf s},\sigma(t))$ denote the
same denoiser's clean-token probability at training position $i$.
The objective applies inverse-noise weighting to masked positions:
\begin{equation}
 \mathcal L_{\rm denoise}(\theta)=
 \mathbb E_{\mathbf s,t,\mathbf m}\left[
 \frac{1}{S}\sum_{i=1}^{S}\frac{m_i}{t}
 \big(-\log p_\theta(s_i\mid\widetilde{\mathbf s},\sigma(t))\big)
 \right].
 \label{eq:training}
\end{equation}
The mask token is an input corruption state; the output head predicts
clean vocabulary tokens. Both recurrent directions, fusion gates,
noise modulation, embeddings, and feed-forward layers are trained
jointly. Section~\ref{sec:setup} describes the experimental settings.

\subsection{Full-sequence generation}
\label{sec:generation}
Given observed context $\mathbf x$ and answer length $N$, initialize
$\mathbf u^{(0)}=\mask^N$ and use $K$ denoising rounds. Each round
scans $[\mathbf x;\mathbf u^{(k-1)}]$ with fresh recurrent state,
so predictions at unresolved positions can use visible tokens on
either side. Figure~\ref{fig:architecture}(b) shows how the updated
canvas feeds the next call to the same denoiser.

The default generator uses stochastic absorbing-state sampling.
At round $k\in\{1,\ldots,K\}$, let
$t_{k-1}=1-(k-1)/K$ and $t_k=1-k/K$. The denoiser predicts clean
tokens conditioned on $\sigma(t_{k-1})$. Independently for each
unresolved answer position, draw a reveal indicator and a candidate:
\begin{equation}
 a_i^{(k)}\sim\operatorname{Bernoulli}(r_k),\qquad
 r_k=\frac{t_{k-1}-t_k}{t_{k-1}},\qquad
 \tilde y_i^{(k)}\sim
 q_\theta^i(\cdot\mid\mathbf x,\mathbf u^{(k-1)},t_{k-1}).
 \label{eq:reverse-reveal}
\end{equation}
Set $u_i^{(k)}=\tilde y_i^{(k)}$ when $a_i^{(k)}=1$ and retain
$u_i^{(k-1)}$ otherwise. Already visible tokens remain unchanged.
The final round has $r_K=1$, so every remaining mask is revealed.
Within each round, candidate draws and reveal indicators are mutually
independent conditional on the pre-reveal canvas. Revealed tokens
provide conditioning for later rounds. The document-task
evaluation uses LLaDA confidence sampling
\citep{nie2025llada}, as specified in
Section~\ref{sec:document-tasks}.

\paragraph{Computational cost.}
For fixed model dimensions, each bidirectional recurrent pass has
$O(H+N)$ sequence-mixing cost, and $K$ full-canvas passes require
$O(K(H+N))$ mixing operations. The recurrent state size is independent
of sequence length, while the token canvas, activations, and vocabulary
outputs scale with the processed length. Complete decoding also
includes output-head computation and token sampling or selection;
its cost depends on the number of rounds and the decoding policy.
\section{Experimental Setup}
\label{sec:setup}
\paragraph{Benchmarks.}
Text modeling covers PTB, WikiText-2, LM1B, LAMBADA, AG News,
PubMed, and arXiv
\citep{marcus1993ptb,merity2017wikitext,chelba2014onebillion,paperno2016lambada,zhang2015agnews,cohan2018scientific}.
We also evaluate six zero-shot question-answering tasks, continuation
on News, Story, and Wiki, 16 LongBench-derived document tasks,
packed-text length extrapolation through 64K, and decoding throughput.

\paragraph{Baselines.}
Our experimental comparisons focus on models below 3B total parameters.
The published DCLM references are MDLM and DiffuMamba from
\citet{singh2025diffumamba}; they share LaLanD's corpus, tokenizer,
training context, and scale-specific token budgets. MDLM is the
full-attention reference. MDLM-OWT and BD3-LM are OpenWebText
checkpoints \citep{sahoo2024mdlm,arriola2025blockdiffusion}
that use GPT-2 tokenization.

We use the DiffuMamba label throughout, with configurations identified
by their scales in the tables. The 0.24B continuation baseline is
trained in this work. The 2.74B entry uses
\texttt{voloshko/bidi-mamba2-1.3b-mdlm} \citep{voloshko2026model}
with GPT-NeoX tokenization. These checkpoint-level panels compare
systems with different pretraining histories and parameter counts;
they do not isolate architectural effects.

\paragraph{Pretraining settings.}
We train LaLanD from scratch on DCLM \citep{li2024dclm} at nominal
scales of 0.24B and 1.3B, using 25B and 120B tokens, respectively.
Their total parameter counts are 0.312B and 1.579B; LaLanD scale labels
in the tables refer to the nominal configuration scales. Both use
GPT-2 tokenization and 1K-token training windows. At the published
1.3B configuration scale, MDLM and DiffuMamba contain 1.291B
and 1.681B parameters, respectively \citep{singh2025diffumamba}.

\paragraph{Evaluation and generation protocols.}
LaLanD's perplexity proxy is the exponential of its per-token
masked-denoising objective, estimated with eight Monte Carlo draws
at 1K. Our question-answering evaluations use 128 masking draws per
candidate and normalized conditional-choice scores. The six-task
panel applies that scorer across the evaluated models; the four-task
panel also retains published reference scores. Native-token objectives
use each checkpoint's tokenizer. Output budgets, document metrics,
decoding policies, and timing conditions are specified alongside the
corresponding results below.

\paragraph{Table notation.}
Bold marks the best value in each comparable metric column, including ties. Native-token objectives are not ranked across
tokenizers, and the fixed 1K normalization values are left unhighlighted.

\section{Experimental Results}
\label{sec:experiments}
\label{sec:evaluation}
The main results focus on the 1.3B configuration, component ablations,
and long-context evaluation. Additional small-scale, continuation,
fusion, and timing results are provided in
Appendices~\ref{sec:additional-quality}--\ref{sec:decoding-cost}.

\subsection{Text modeling}
At 1.3B with 120B training tokens,
LaLanD records lower estimates than both published references on
PTB, WikiText-2, LM1B, LAMBADA, and AG News; DiffuMamba remains
lower on PubMed and arXiv (Table~\ref{tab:rb-language}(a)).
\begin{table}[H]
\begingroup
\centering
\caption{\textbf{1.3B text modeling and published QA references.}
(a) Seven-corpus masked-diffusion PPL ($\downarrow$); (b) zero-shot accuracy
(\%, $\uparrow$). MDLM and DiffuMamba results are reported by
\citet{singh2025diffumamba}; the
remaining rows are evaluated in this work,
with exponentiated denoising objectives for LaLanD PPL and normalized
conditional-choice scoring for QA.}
\label{tab:rb-language}
\footnotesize
\setlength{\tabcolsep}{1.5pt}
\renewcommand{\arraystretch}{1.04}
\begin{tabular*}{\linewidth}{@{\extracolsep{\fill}}lrrrrrrrrr@{}}
\toprule
\multicolumn{10}{@{}l}{\textbf{(a) Held-out text-modeling perplexity $\downarrow$}}\\
Model & Scale (B) & Tokens & PTB & Wiki & LM1B & LAMB. & AGN & PubM. & arXiv\\
\midrule
MDLM & 1.3 & 120B & 101.14 & 36.63 & 99.72 & 36.73 & 67.53 & 23.03 & 23.25 \\
DiffuMamba & 1.3 & 120B & 99.04 & 34.74 & 102.01 & 36.04 & 68.75 & \textbf{22.35} & \textbf{22.98} \\
LaLanD & 1.3 & 120B & \textbf{48.17} & \textbf{29.97} & \textbf{63.93} & \textbf{28.62} & \textbf{46.70} & 24.27 & 24.90 \\
\bottomrule
\end{tabular*}\par
\vspace{5pt}
\begin{tabular*}{\linewidth}{@{\extracolsep{\fill}}lrrrrrr@{}}
\toprule
\multicolumn{7}{@{}l}{\textbf{(b) Zero-shot question-answering accuracy (\%, $\uparrow$)}}\\
Model & Scale (B) & Tokens & OBQA & Hella. & PIQA & LogiQA\\
\midrule
MDLM & 1.3 & 120B & 26.61 & 34.97 & 60.64 & 21.86 \\
DiffuMamba & 1.3 & 120B & 32.12 & 37.74 & 62.56 & \textbf{29.87} \\
LaLanD & 1.3 & 120B & \textbf{32.40} & \textbf{41.84} & \textbf{66.81} & 25.65 \\
\bottomrule
\end{tabular*}
\endgroup
\end{table}

\subsection{Zero-shot question answering}
The four-task panel in Table~\ref{tab:rb-language}(b) compares
LaLanD's normalized conditional-choice scores with the published
MDLM and DiffuMamba results. LaLanD 1.3B records 32.40\% on
OpenBookQA, 41.84\% on HellaSwag, and 66.81\% on PIQA, compared
with published DiffuMamba scores of 32.12\%, 37.74\%, and 62.56\%.
DiffuMamba is higher on LogiQA, at 29.87\% versus 25.65\%.

Table~\ref{tab:rb-full-qa} extends the evaluation to ARC-Easy and
ARC-Challenge \citep{clark2018arc} and applies the same
conditional-choice scorer to all rows. LaLanD 1.3B reaches a
six-task mean of 40.11\%, the highest in this panel and 0.56 percentage
points above the 2.74B DiffuMamba configuration (39.55\%).
LaLanD also has the highest PIQA and OpenBookQA scores. DiffuMamba
leads on ARC-Easy and HellaSwag, MDLM-OWT on ARC-Challenge, and
BD3-LM on LogiQA.
\begin{table}[H]
\begingroup
\centering
\caption{\textbf{Zero-shot question answering.}
Accuracy (\%, $\uparrow$) from a shared normalized
conditional-choice scorer on six tasks; Mean$_6$ is the unweighted mean.}
\label{tab:rb-full-qa}
\footnotesize
\setlength{\tabcolsep}{2.0pt}
\renewcommand{\arraystretch}{1.04}
\begin{tabular*}{\linewidth}{@{\extracolsep{\fill}}lrrrrrrrr@{}}
\toprule
Model & Scale (B) & ARC-e & ARC-c & Hella. & PIQA & OBQA & LogiQA & Mean$_6$\\
\midrule
MDLM-OWT & 0.17 & 36.10 & \textbf{25.70} & 33.00 & 60.00 & 27.40 & 26.00 & 34.70 \\
BD3-LM & 0.17 & 39.20 & 24.60 & 32.50 & 59.30 & 28.20 & \textbf{27.80} & 35.27 \\
DiffuMamba & 2.74 & \textbf{49.40} & 25.50 & \textbf{42.70} & 64.50 & 29.80 & 25.40 & 39.55 \\
LaLanD & 1.3 & 48.95 & 25.00 & 41.84 & \textbf{66.81} & \textbf{32.40} & 25.65 & \textbf{40.11} \\
\bottomrule
\end{tabular*}
\endgroup
\end{table}

\subsection{Document reading and long-context understanding}
\label{sec:document-tasks}
The LongBench-derived evaluation \citep{bai2024longbench} covers
all 3,750 examples across 16 tasks for each model. It uses a
131,072-token prefix budget, a 64-token answer budget, seed 42, and
LLaDA confidence sampling \citep{nie2025llada}. The seven reading tasks
use token F1, four summarization tasks use ROUGE-L, TREC and the
passage tasks use accuracy, and the two code tasks use edit
similarity. Scores are reported on a 0--100 scale. LaLanD's observed
prefix lengths have a median of 10.2K tokens, a 90th percentile of
21.4K, and a maximum of 95.6K.
LaLanD (1.3B) exceeds DiffuMamba (2.74B) on all seven reading tasks
and 14 of the full 16 tasks, reaching a macro mean of 6.65 versus
5.07, a gain of 1.58 points (Table~\ref{tab:rb-longbench-panel}).
On summarization, LaLanD
scores higher on GovReport and SAMSum, while DiffuMamba scores
higher on QMSum and MultiNews. LaLanD also leads on TREC, passage
retrieval and counting, and both code-completion tasks, LCC and
RepoBench-P.
\begin{table}[H]
\begingroup
\centering
\caption{\textbf{LongBench-derived document tasks.}
Evaluation on the full test splits of 16 LongBench tasks
\citep{bai2024longbench} (3,750 examples per model).
Scores are on a 0--100 scale; Mean$_{16}$ is the unweighted task mean.
MFQA is MultiFieldQA-en; 2Wiki is 2WikiMQA.
Best results are bolded.}
\label{tab:rb-longbench-panel}
\footnotesize
\setlength{\tabcolsep}{1.6pt}
\renewcommand{\arraystretch}{1.04}

\begin{tabular*}{\linewidth}{@{\extracolsep{\fill}}lrrrrrrrr@{}}
\toprule
\multicolumn{9}{@{}l}{\textbf{(a) Reading comprehension (F1, $\uparrow$)}}\\
Model & Scale (B) & Narr. & Qasper & MFQA & Hotpot & 2Wiki & MuSiQue & Trivia\\
\midrule
DiffuMamba & 2.74
& 1.99
& 3.50
& 4.23
& 1.21
& 1.52
& 0.62
& 3.36 \\
LaLanD & 1.3
& \textbf{3.62}
& \textbf{5.80}
& \textbf{7.31}
& \textbf{3.34}
& \textbf{4.97}
& \textbf{1.55}
& \textbf{9.22} \\
\bottomrule
\end{tabular*}\par

\vspace{4pt}

\begin{tabular*}{\linewidth}{@{\extracolsep{\fill}}lrrrrrr@{}}
\toprule
\multicolumn{7}{@{}l}{\textbf{(b) Summarization (ROUGE-L) and TREC accuracy, $\uparrow$}}\\
Model & Scale (B) & GovReport & QMSum & MultiNews & SAMSum & TREC\\
\midrule
DiffuMamba & 2.74
& 11.29
& \textbf{9.87}
& \textbf{10.71}
& 5.91
& 3.50 \\
LaLanD & 1.3
& \textbf{11.33}
& 7.24
& 8.70
& \textbf{6.60}
& \textbf{4.00} \\
\bottomrule
\end{tabular*}\par

\vspace{4pt}

\begin{tabular*}{\linewidth}{@{\extracolsep{\fill}}lrrrrrr@{}}
\toprule
\multicolumn{7}{@{}l}{\textbf{(c) Retrieval/counting accuracy and code edit similarity, $\uparrow$}}\\
Model & Scale (B) & Retrieval & Count & LCC & RepoBench & Mean$_{16}$\\
\midrule
DiffuMamba & 2.74
& 1.00
& 0.00
& 10.84
& 11.55
& 5.07 \\
LaLanD & 1.3
& \textbf{2.00}
& \textbf{0.50}
& \textbf{15.95}
& \textbf{14.31}
& \textbf{6.65} \\
\bottomrule
\end{tabular*}

\endgroup
\end{table}

\subsection{Length extrapolation}
Length probes use WikiText-2, arXiv, and LAMBADA. Our evaluations
re-pack held-out text with document delimiters and average each
corpus's PPL ratio to its 1K value. Table~\ref{tab:rb-scaling}
reports the mean of these three per-corpus ratios for LaLanD and
the 2.74B DiffuMamba configuration from 512 tokens through 64K.

LaLanD, trained on 1K-token windows, records a 64K-to-1K ratio of
0.901, compared with 21.720 for the 2.74B DiffuMamba
configuration. Its packed-text objective
remains stable across the tested lengths through 64K. These
length-normalized measurements describe each model's change with
context length; the document-task panel separately measures its
ability to produce answers from long inputs.

\begin{table}[H]
\begingroup
\centering
\caption{\textbf{Length extrapolation.}
Mean of the WikiText-2, arXiv, and LAMBADA per-corpus PPL ratios
relative to 1K ($\downarrow$).}
\label{tab:rb-scaling}
\footnotesize
\setlength{\tabcolsep}{1.6pt}
\renewcommand{\arraystretch}{1.04}
\begin{tabular*}{\linewidth}{@{\extracolsep{\fill}}lrrrrrrrrr@{}}
\toprule
\multicolumn{10}{@{}l}{\textbf{Relative perplexity $\downarrow$}}\\
Model & Scale (B) & 512 & 1K & 2K & 4K & 8K & 16K & 32K & 64K\\
\midrule
DiffuMamba & 2.74 & 1.139 & 1.000 & \textbf{0.928} & 0.962 & 1.289 & 2.445 & 7.537 & 21.720 \\
LaLanD & 1.3 & \textbf{1.115} & 1.000 & 0.947 & \textbf{0.913} & \textbf{0.908} & \textbf{0.902} & \textbf{0.895} & \textbf{0.901} \\
\bottomrule
\end{tabular*}
\endgroup
\end{table}

\subsection{Component ablation}
The architectures combine context differently. Full-attention MDLM
mixes every pair of positions directly. DiffuMamba uses selective
state-space updates with additive directional integration, while
LaLanD combines forward and reverse recurrent representations through
a token-dependent gate. In the 2B-token component study, the full
bidirectional configuration attains a four-corpus denoising objective
of 5.799 nats/token, compared with 6.699 for the forward-only variant
and 5.836 without noise modulation (Table~\ref{tab:rb-components}).
The forward-only configuration removes the reverse branch, changing
both directional access and model capacity.

\begin{table}[H]
\begingroup
\centering
\caption{\textbf{Component ablation.} Four-corpus masked-token denoising objective
(nats/token, $\downarrow$), with 2B training tokens per configuration.
Forward-only removes the reverse branch and its parameters.}
\label{tab:rb-components}
\footnotesize
\setlength{\tabcolsep}{2.0pt}
\renewcommand{\arraystretch}{1.04}
\begin{tabular*}{\linewidth}{@{\extracolsep{\fill}}lrrrrr@{}}
\toprule
Configuration & Scale (B) & PTB & LAMBADA & AG News & WikiText\\
\midrule
Full model & 0.24 & \textbf{6.445} & \textbf{4.505} & \textbf{6.244} & \textbf{6.000} \\
Forward-only & 0.24 & 7.236 & 5.558 & 7.129 & 6.872 \\
Without noise modulation & 0.24 & 6.463 & 4.530 & 6.291 & 6.061 \\
\bottomrule
\end{tabular*}
\endgroup
\end{table}

\section{Discussion}

LaLanD combines two complementary mechanisms: bidirectional RWKV-7
recurrence integrates information across token positions within each
denoising pass, while masked diffusion progressively refines predictions
using newly revealed tokens. In the 0.24B component study, the full
bidirectional configuration reduces the four-corpus denoising objective
from 6.699 to 5.799 nats/token relative to the forward-only configuration
(Table~\ref{tab:rb-components}). The comparison changes both directional
access and capacity because the forward-only variant removes the reverse
branch. Noise-level modulation further lowers the objective from 5.836
to 5.799 nats/token.

LaLanD's learned directional gate balances forward and reverse recurrent
representations for each token and feature dimension. This allows the
denoiser to adjust their relative contributions according to the local
representation. Fusion-form and initialization results are provided in
Appendix~\ref{sec:fusion-sensitivity}. Long-document question answering and code
infilling motivate further study of this mechanism: their predictions
can depend on evidence at different locations and on constraints from
both preceding and subsequent text. Examining how the gate responds to
evidence location, dependency structure, and diffusion noise would help
characterize this behavior.

From-scratch experiments show stronger text-modeling performance at the
larger evaluated scale. Fixed-size recurrent states preserve linear
sequence-mixing complexity per denoising pass, while complete decoding
cost also depends on the number of passes, output-head computation,
and the sampling policy. These results support further development of bidirectional
recurrent diffusion for long-context language modeling.

\section{Conclusion}

We introduced LaLanD, a bidirectional recurrent diffusion language model
that combines global contextual prediction with linear-cost sequence
mixing. By integrating forward and reverse RWKV-7 representations through
content-adaptive directional gating, LaLanD enables masked positions to
incorporate information from both directions and progressively refine
their predictions across denoising rounds. From-scratch pretraining
shows stronger performance at the larger evaluated scale: at 1.3B,
LaLanD improves reported perplexity estimates over MDLM and DiffuMamba
on five of seven text-modeling corpora and obtains the highest
six-task QA mean among the evaluated checkpoints. It also exceeds
the 2.74B DiffuMamba configuration on 14 of 16 document tasks
and maintains stable packed-text modeling through 64K tokens.
The architecture and evaluation define a compact recurrent
diffusion model family for continued work on long-context language
modeling.

\clearpage

\bibliographystyle{iclr2027_conference}
\bibliography{references}

\clearpage
\appendix
\numberwithin{table}{section}

\section{Additional Quality Evaluations}
\label{sec:additional-quality}

\subsection{Small-scale text modeling and question answering}
At 0.24B with 25B training tokens, LaLanD's PTB estimate is 153.12
and its LAMBADA estimate is 46.84, compared with 153.47 for MDLM
on PTB and 46.66 for DiffuMamba on LAMBADA. The best published
reference is lower on each of the seven corpora
(Table~\ref{tab:rb-small-ppl}(a)).

The six-task question-answering mean at this scale is 32.60\%,
compared with 34.70\% for MDLM-OWT and 35.27\% for BD3-LM
(Table~\ref{tab:rb-small-ppl}(b)). The same normalized
conditional-choice scorer is used for all three rows.
LaLanD uses 25B DCLM training tokens; the BD3-LM training
budget is 524B tokens.
Increasing LaLanD from 0.24B to 1.3B improves every text-modeling
score and all six QA scores (Tables~\ref{tab:rb-language}
and~\ref{tab:rb-full-qa}).

\begin{table}[H]
\begingroup

\centering
\caption{\textbf{Supplementary small-scale quality results.}
(a) Seven-corpus PPL after 25B DCLM training tokens ($\downarrow$).
MDLM and DiffuMamba are published results \citep{singh2025diffumamba};
LaLanD is evaluated in this work.
(b) Six-task QA accuracy (\%, $\uparrow$) for LaLanD 0.24B and
the 0.17B checkpoints; Mean$_6$ is the unweighted task mean.}
\label{tab:rb-small-ppl}
\footnotesize
\setlength{\tabcolsep}{1.5pt}
\renewcommand{\arraystretch}{1.04}
\begin{tabular*}{\linewidth}{@{\extracolsep{\fill}}lrrrrrrrrr@{}}
\toprule
\multicolumn{10}{@{}l}{\textbf{(a) Text-modeling perplexity $\downarrow$}}\\
Model & Scale (B) & Tokens & PTB & Wiki & LM1B & LAMB. & AGN & PubM. & arXiv\\
\midrule
MDLM & 0.24 & 25B & 153.47 & \textbf{49.06} & \textbf{142.25} & 49.06 & \textbf{105.06} & \textbf{29.83} & 43.79 \\
DiffuMamba & 0.24 & 25B & \textbf{99.04} & 51.35 & 169.92 & \textbf{46.66} & 112.59 & 33.98 & \textbf{33.20} \\
LaLanD & 0.24 & 25B & 153.12 & 88.25 & 148.76 & 46.84 & 145.99 & 60.98 & 56.43 \\
\bottomrule
\end{tabular*}\par
\vspace{5pt}

\begin{tabular*}{\linewidth}{@{\extracolsep{\fill}}lrrrrrrrr@{}}
\toprule
\multicolumn{9}{@{}l}{\textbf{(b) Zero-shot question answering (\%, $\uparrow$)}}\\
Model & Scale (B) & ARC-e & ARC-c & Hella. & PIQA & OBQA & LogiQA & Mean$_6$\\
\midrule
MDLM-OWT & 0.17 & 36.10 & \textbf{25.70} & \textbf{33.00} & \textbf{60.00} & 27.40 & 26.00 & 34.70 \\
BD3-LM & 0.17 & \textbf{39.20} & 24.60 & 32.50 & 59.30 & \textbf{28.20} & \textbf{27.80} & \textbf{35.27} \\
LaLanD & 0.24 & 36.28 & 23.04 & 28.64 & 59.03 & 27.40 & 21.20 & 32.60 \\
\bottomrule
\end{tabular*}
\endgroup
\end{table}

\subsection{Continuation quality and native denoising}
The continuation comparison uses 0.24B configurations
with 16-token prefixes and 64-token outputs on News (5,000 examples),
Story (5,000), and Wiki (1,792). MAUVE measures similarity to the
reference-text distribution using GPT-2 features
\citep{pillutla2021mauve}; Rep-4 measures repeated four-grams
\citep{holtzman2020degeneration}. Each model uses its selected
sampling configuration.

LaLanD has higher continuation MAUVE than DiffuMamba on News and
Wiki, while DiffuMamba is higher on Story. LaLanD has lower
four-gram repetition on all three corpora
(Table~\ref{tab:rb-generation}(b)). Panel (a) reports native-token
denoising objectives using each model's tokenizer. Within LaLanD,
scaling from 0.24B to 1.3B lowers this objective on all four corpora.

\begin{table}[H]
\begingroup
\centering
\caption{\textbf{Text modeling and continuation.}
(a) Native-token text-modeling objectives (nats/token), using each
checkpoint's tokenizer (Section~\ref{sec:setup}); values are not ranked
across tokenizers.
(b) MAUVE ($\uparrow$) \citep{pillutla2021mauve} and four-gram repetition
($\downarrow$) \citep{holtzman2020degeneration}, evaluated with
16-token prefixes and 64-token continuations from 0.24B models.}
\label{tab:rb-generation}
\footnotesize
\setlength{\tabcolsep}{2.0pt}
\renewcommand{\arraystretch}{1.04}
\begin{tabular*}{\linewidth}{@{\extracolsep{\fill}}lrrrrr@{}}
\toprule
\multicolumn{6}{@{}l}{\textbf{(a) Native-token objective (nats/token)}}\\
Model & Scale (B) & PTB & WikiText & LAMBADA & AG News\\
\midrule
MDLM-OWT & 0.17 & 4.43 & 3.87 & 3.89 & 4.38 \\
BD3-LM & 0.17 & 4.48 & 3.90 & 3.80 & 4.24 \\
LaLanD & 0.24 & 5.03 & 4.48 & 3.85 & 4.98 \\
DiffuMamba & 2.74 & 4.30 & 3.92 & 4.01 & 4.55 \\
LaLanD & 1.3 & 3.87 & 3.40 & 3.35 & 3.84 \\
\bottomrule
\end{tabular*}\par
\vspace{5pt}
\begin{tabular*}{\linewidth}{@{\extracolsep{\fill}}lrrrrrrr@{}}
\toprule
\multicolumn{8}{@{}l}{\textbf{(b) 0.24B corpus-conditioned continuation}}\\
Model & Scale (B) & \multicolumn{2}{c}{News ($n=5{,}000$)} &
\multicolumn{2}{c}{Story ($n=5{,}000$)} &
\multicolumn{2}{c}{Wiki ($n=1{,}792$)}\\
\cmidrule(lr){3-4}\cmidrule(lr){5-6}\cmidrule(lr){7-8}
& & MAUVE & Rep-4 & MAUVE & Rep-4 & MAUVE & Rep-4\\
\midrule
DiffuMamba & 0.24 & 0.042 & 0.484 & \textbf{0.365} & 0.423 & 0.156 & 0.424 \\
LaLanD & 0.24 & \textbf{0.051} & \textbf{0.469} & 0.355 & \textbf{0.376} & \textbf{0.184} & \textbf{0.423} \\
\bottomrule
\end{tabular*}
\endgroup
\end{table}

\FloatBarrier
\section{Fusion Sensitivity}
\label{sec:fusion-sensitivity}

We compare learned directional fusion with fixed equal-weight fusion
using 0.24B configurations trained for 2B tokens. The mean denoising
objective over four text corpora is 5.79188 nats/token for learned
fusion with initial bias 0, 5.79233 for fixed fusion with weight 0.5,
and 5.79875 for learned fusion with initial bias 4.
The best learned setting improves on fixed fusion by
0.00045 nats/token. This is a small difference at the tested training
budget.

\section{Decoding Cost}
\label{sec:decoding-cost}

The 1.3B relative-throughput comparison reports two decoding
regimes (Table~\ref{tab:throughput-ratios}). At 64K with full-canvas
decoding, LaLanD reaches $7.3\times$ the MDLM reference throughput,
compared with $8.2\times$ for DiffuMamba. At 256K with block-cache
decoding, the respective ratios are $2.5\times$ and $2.3\times$.
The block-cache column refers to a separate decoding configuration;
its throughput does not measure the full-canvas sampler described in
Section~\ref{sec:generation}. These regime-specific ratios are reported
separately from the full-canvas H100 timings in Table~\ref{tab:rb-forward}.

\begin{table}[H]
\begingroup
\centering
\caption{\textbf{Throughput under two decoding regimes.}
Reported throughput ratios relative to full-attention MDLM
within each regime ($\uparrow$); MDLM and DiffuMamba reference
values follow \citet{singh2025diffumamba}.}
\label{tab:throughput-ratios}
\footnotesize
\setlength{\tabcolsep}{3pt}
\renewcommand{\arraystretch}{1.04}
\begin{tabular*}{\linewidth}{@{\extracolsep{\fill}}lrrr@{}}
\toprule
\multicolumn{4}{@{}l}{\textbf{Throughput ratios (MDLM $=1.0\times$) $\uparrow$}}\\
Model & Scale (B) & Full-canvas / 64K & Block-cache / 256K\\
\midrule
MDLM & 1.3 & $1.0\times$ & $1.0\times$ \\
DiffuMamba & 1.3 & $\boldsymbol{8.2\times}$ & $2.3\times$ \\
LaLanD & 1.3 & $7.3\times$ & $\boldsymbol{2.5\times}$ \\
\bottomrule
\end{tabular*}
\endgroup
\end{table}

\begin{table}[H]
\begingroup
\centering
\caption{\textbf{Forward-pass and complete-decoding measurements.}
(a) LaLanD 1.3B forward-pass processing on one H100;
(b) complete output generation under $K=S/16$ full-canvas calls
for LaLanD and DiffuMamba.}
\label{tab:rb-forward}
\footnotesize
\setlength{\tabcolsep}{3pt}
\renewcommand{\arraystretch}{1.05}
\begin{tabular*}{\linewidth}{@{\extracolsep{\fill}}lrrrr@{}}
\toprule
\multicolumn{5}{@{}l}{\textbf{(a) LaLanD 1.3B single-call profile}}\\
$S$ (tokens) & $K$ (calls) & Input tok/s & ms/call & GPU\\
\midrule
1,024 & 64 & 29,209 & 35.1 & H100\\
16,384 & 1,024 & 37,545 & 436.4 & H100\\
65,536 & 4,096 & 37,728 & 1,737.1 & H100\\
\bottomrule
\end{tabular*}
\par\vspace{4pt}
\begin{tabular*}{\linewidth}{@{\extracolsep{\fill}}lrrrr@{}}
\toprule
\multicolumn{5}{@{}l}{\textbf{(b) Complete decoding, output tokens/s $\uparrow$}}\\
Model & Scale (B) & 1K & 16K & 64K\\
\midrule
DiffuMamba & 2.74 & 131.8 & \textbf{55.0} & \textbf{13.5}\\
LaLanD & 1.3 & \textbf{455.8} & 36.6 & 9.2\\
\bottomrule
\end{tabular*}
\endgroup
\end{table}

A separate H100 timing study at batch size one distinguishes input processing per
model call from completed output generation
(Table~\ref{tab:rb-forward}). LaLanD processes 29,209--37,728 input
tokens per second across 1K--64K canvases. In full-canvas generation
with $K=S/16$ calls for canvas length $S$, its output throughput is
455.8, 36.6, and 9.2 tokens/s at 1K, 16K, and 64K. The
2.74B DiffuMamba configuration is slower at 1K and faster at 16K
and 64K.

With $K=S/16$, the number of full-canvas scans grows with canvas
length, accounting for the drop in output tokens per second.
LaLanD's sequence mixing is linear in canvas length per call;
complete generation cost also depends on the call count and the
decoding regime.

\end{document}